\PassOptionsToClass{12pt}{jmlr}
\PassOptionsToPackage{hyphens}{url}
\PassOptionsToPackage{dvipsnames}{xcolor}
\documentclass[pmlr]{jmlr}
\jmlrproceedings{}{}\jmlrvolume{}\jmlrpages{}\jmlryear{2026}
\jmlrworkshop{Preprint, December 30, 2026}
\usepackage[T1]{fontenc}
\usepackage{times}
\usepackage{microtype,mathtools,booktabs,float,array}

\definecolor{paperlink}{HTML}{205978}
\hypersetup{colorlinks=true,citecolor=paperlink,linkcolor=paperlink,urlcolor=paperlink}
\title[When Membership Queries Match the Cost of Coding]{When Membership Queries Match the Cost of Coding}
\author{\Name{Jianghong Zhou} \Email{\normalfont\small\href{mailto:zhoujianghong232@gmail.com}{\textcolor{black}{zhoujianghong232@gmail.com}}}\\
 \Name{Hao Rong}\\
 \Name{Chen Lin}}
\hypersetup{pdfauthor={Jianghong Zhou, Hao Rong, Chen Lin},
 pdftitle={When Membership Queries Match the Cost of Coding},pdfsubject={Learning theory},hypertexnames=false}
\newcommand{\VC}{\operatorname{VC}}

\newcommand{\floor}[1]{\lfloor #1\rfloor}
\newcommand{\ceil}[1]{\lceil #1\rceil}
\newcommand{\bin}[2]{\binom{#1}{#2}}
\newcommand{\K}{K_t^*}
\newtheorem*{algcor}{Corollary}
\begin{document}
\maketitle
\begin{abstract}
A prefix code identifies a target of prior probability $p_x$ with at most $\lceil\log_2(1/p_x)\rceil$ binary questions. A learner asking for labels can spend arbitrarily many queries even when $p_x=0.99$. We prove that a bounded star number is necessary and sufficient to close this gap to an additive constant on every finite pool. The star number $t$ counts how many labels one target can force us to check on a subpool, each through a rival that differs only there. For every prior we build one tree that meets the coding benchmark up to a constant depending only on $t$, simultaneously for all targets. We plan backwards, charging each target only when deleting a test creates ambiguity for it. For fixed $t$, the largest optimal worst-case depth on $d$ examples at star number at most $t$ is $\lfloor t/2\rfloor\log_2 d+O_t(1)$.
\end{abstract}
\begin{keywords}
Exact learning, membership queries, star number, pointwise redundancy
\end{keywords}

\section{Why a likely answer can be expensive to verify}\label{sec:intro}
How much is a good prediction worth if the learner must verify it? A machine is healthy with probability $0.99$. One unrestricted question could confirm that diagnosis. With only individual component tests, even five clean readings out of six leave a possible fault in the last component. Certifying the most likely diagnosis takes every test.
\begin{figure}[htbp]
\centering
\includegraphics[width=.95\linewidth]{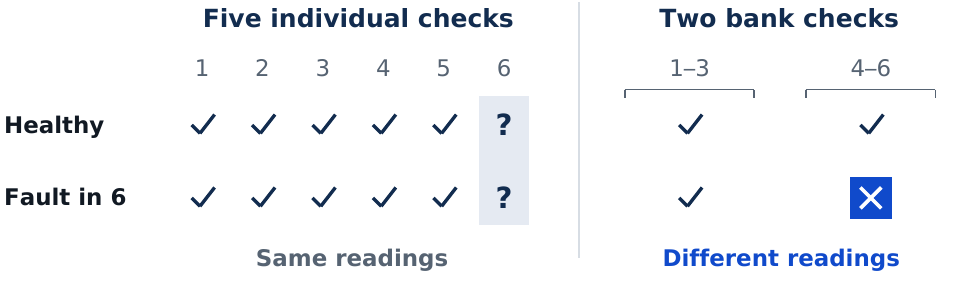}
\caption{Two machines that differ only in component 6. A bank sensor checks three components at once. Two clear readings certify health.}
\label{fig:diagnosis}
\end{figure}

On the same image features, two classifier families can agree in size, prior weights and VC dimension. Yet verifying the most likely labeling can take at most two queries in one family and every label in the other.

\FloatBarrier
\paragraph{From coding to exact learning.}
With unrestricted binary questions, a prefix code gives a decision tree by asking for one bit at a time \citep{cover06}. In exact learning by membership queries \citep{angluin88}, each available example supplies one particular question. A rival that disagrees with the target on just that example forces us to ask it. In active learning, \citet{hanneke2015star} used the star number to count such isolated disagreements and characterize label complexity in low-noise regimes. We show that the same count decides when label queries can match a code up to a constant, for every target under every prior.
\paragraph{Model.}
The known, nonempty table $C\subseteq\{0,1\}^d$ consists of distinct labelings of a finite pool. A membership query asks for one coordinate of the unknown row $x$. Given a strictly positive prior $p$, choose a deterministic tree $T$ that identifies every row without error. Computation is free. With $q_T(x)$ the depth of its leaf and logarithms in base two unless written $\ln$, define
\[
 R(C)=\sup_{p>0}\min_T\max_{x\in C}\{q_T(x)+\log p_x\},
 \qquad R_{\mathrm{pool}}(C)=\max_{J\subseteq[d]}R(C|_J).
\]
The expression in braces subtracts $\log(1/p_x)$, the information content of $x$, from its query count. We call it the \emph{redundancy} at $x$. The order of optimization matters. The learner knows the prior before choosing the tree, and that same tree has to work for every possible row.

A projection $C|_J$ keeps only the labels in $J$, merging identical rows. Its prior can be chosen afresh. A \emph{star} of order $j$ consists of a center and all $j$ one-bit neighbors on a projection onto $j$ coordinates. The center must occur there. The maximum order is the star number $\sigma(C)$ \citep{hanneke2015star}. Deleting rows or columns cannot increase it. Write $\K=\sup_{\sigma(C)\le t}R(C)$.

The cost of finding the right tests can rival the cost of running them. Even under a uniform prior, locating an active panel and then checking its lights can force nearly $2t$ extra queries on one target. Our construction bounds the overhead for every prior by $(6+o(1))t^2\log t$ as $t$ grows.

\begin{theorem}[Identification on every subpool]\label{thm:cost}
For every integer $t\ge1$ and table $C$ with $\sigma(C)=t$,
\[
 t\le R_{\mathrm{pool}}(C)\le\K\le B(t,t),\qquad
 B(t,z)=6t^2\min_{j=2,\ldots,t+1}\frac{j}{j-1}\log\!\big(2j(z+1)\big).
\]
For integers $m\ge2$ and $k\ge1$ with $m(k+1)-1\le t$, we have $\K\ge t+(m-1)k-\log(m\binom{t}{k-1})$. In particular, $\K\ge2t-(\sqrt2+o(1))\sqrt{t\log t}$.
Moreover $K_1^*=1$ and $K_2^*=2$.
\end{theorem}

\paragraph{Why subpools matter.}
Project onto a witnessing star and let its center have probability tending to one. Each coordinate is indispensable on that row, proving the first inequality. The second follows by projection. Thus an arbitrary binary class has finite star number if and only if its restrictions to finite pools have uniformly bounded $R$, since every star has a finite witness. In Figure~\ref{fig:diagnosis}, removing the bank sensors restores the six forced checks. More generally, order $d\ge2$ faults with the healthy state between two nonempty groups. Add all tests asking whether the diagnosis lies in a prefix. These include both group checks up to reversing an answer. No single test isolates health. Ordered search gives overhead at most two, and concentrating the prior on health gives the reverse bound. Thus $R(C)=2$ but $R_{\mathrm{pool}}(C)\ge d$.

\paragraph{The same images, two annotation costs.}
Image annotation and linear evaluation of learned representations motivate a concrete comparison \citep{gal17,chen20}. Fix a pool of $d\ge3$ images with distinct feature vectors at the vertices of a strictly convex polygon. Suppose we want to recover every binary label on the pool and the labeling rule belongs to the specified family.

First fix a direction giving distinct scores and learn only the threshold. Every possible labeling is a cut in one ordered list. On any subpool only the two neighbors of the cut can move individually, so $\sigma\le2$. Theorem~\ref{thm:cost} gives a single tree with at most $\log(1/p_x)+2$ queries for each labeling $x$.

Now allow the line to rotate, but keep only classifiers marking at most one image positive. A line can isolate each vertex. Both families have $d+1$ labelings and VC dimension one. Each can label an individual image either way, and neither realizes all four patterns on a pair.

Give the all-negative labeling probability $0.99$ in each family and spread the rest uniformly. In the first family its depth is at most two since $\log_2(1/0.99)+2<3$. In the second, each unqueried image could be the unique positive, so every tree needs all $d$ labels. The prior weights, representation and VC dimension agree. The star numbers are $2$ and $d$, respectively.

\paragraph{Why pointwise?}
Training on prior $p$ and testing on $q$ gives expected depth at most $H(q)+D_{\mathrm{KL}}(q\Vert p)+B(t,t)$ by summation. For simultaneous guarantees, build for $(p+\mathrm{Unif}(C))/2$. Each depth is at most $\min\{\log(1/p_x),\log|C|\}+1+B(t,t)$. Since entropy and $\log|C|$ lower-bound the respective optima, this one tree approximates both mean and maximum depth within $1+B(t,t)$ additively. For more general testing costs and diagnosis tasks, \citet{cicalese14} give simultaneous logarithmic approximation factors.

\paragraph{Three steps.}
Knowing how many tests are forced does not tell us which question to ask first. We instead pick the last search, when all other answers are available. Only targets that still have a rival pay for that search. Repeating this argument controls the total charge (Sections~\ref{sec:tasks}--\ref{sec:reverse}). Finding a panel and checking it can each cost nearly $t$ queries (Section~\ref{sec:lower}). The extremal count of labelings then gives the sharp leading depth coefficient $\floor{t/2}$ on growing pools (Section~\ref{sec:pool}).

\subsection{From worst-case depth to a guarantee for each target}
Two classical questions meet here. Which tests make logarithmic search possible? How close can a restricted search come to the length of a codeword? The first concerns the deepest leaf. The second gives every leaf a different budget.
\paragraph{Local decision trees.}
For a fixed infinite binary information system, \citet[Definition 1 and Proposition 1]{dm23} trace a dichotomy to \citet[Theorem 4.3]{moshkov05}. With only the listed attributes available, the maximum optimal deterministic depth over problems using at most $d$ attributes is $\Theta(\log d)$ under their reduction condition and $d$ otherwise. Injective decisions on realized patterns give the hardest problem on any list. Reduction asks that every consistent finite conjunction admit an equivalent subcollection of bounded size. The least bound equals the star number. A solution of a minimal subcollection is a center, and removing each retained equation admits a witness violating just that equation. Conversely, on the star coordinates every center equation is indispensable. We give a pointwise information bound with additive cost depending only on $t$, and the exact leading depth coefficient across classes at fixed $t$.

\paragraph{Exact learning.}
Teaching dimensions control identification depth \citep{hegedus95}. Moshkov's bound as stated by \citet[Lemma 8]{bshouty18}, combined with \citet[proof of Theorem 6]{hanneke24}, gives $O(t+(t/\log(t+1))\log|C|)$. For a uniform prior this bound can be smaller when $\log |C|\ll t\log^2t$. Our upper bound has smaller order when $\log |C|\gg t\log^2t$ and $t$ grows. We retain coefficient one on $\log(1/p_x)$, necessary even on long threshold chains by leaf counting under the uniform prior.

\paragraph{Generalized binary search.}
Generalized binary search has logarithmic worst-case depth under a uniform coherence condition together with bounded neighborliness \citep{nowak09} or bounded split-neighborliness \citep{mussmann18}. Our construction instead bounds the cost of identifying each target under its given prior.

\paragraph{Active learning and compression.}
An isolated disagreement can force a single query. In our proof it can also witness the necessity of an entire ordered search. The minimum centered star number also bounds stable unlabeled compression size \citep[Theorem 23]{hanneke24}. A compressor sees the labels before choosing a certificate. Our learner must discover them.

\paragraph{Restricted coding.}
Arbitrary binary questions give the minimum maximum pointwise redundancy problem \citep{baer08}, with overhead below one by prefix coding. \citet{dagan17} attain expected cost at most $H(p)+1$ with comparisons and equality tests. Here the table fixes all tests. Even an equality test for one specific row may be missing. We ask for a single tree meeting a bound on \emph{every} row and quantify the loss through the stars of the supplied table.

\section{Decomposing the table into ordered searches}\label{sec:tasks}

A prefix test lets us search an ordered list efficiently. Our first step is to find enough ordered lists inside an arbitrary table. To see what qualifies, imagine three tests with nested positive sets. Their only possible answer strings are $000,001,011,111$. One query to the middle test separates the first two strings from the last two. The same idea works for a chain of any length.

\paragraph{The elementary operation.}
On a current row set $V$, identify a column with its one-set.
A chain of nested one-sets has ordered answer patterns. After adding sentinels $\varnothing,V$, the patterns correspond to gaps $B\setminus A$ of consecutive sets $A\subsetneq B$. Any nontrivial prefix of the patterns is tested by one column. This remains true when further conditioning removes some patterns.

\begin{lemma}[Ordered search]\label{lem:order}
For any positive distribution on the surviving patterns, there is a search using at most $\log(1/u)+2$ labels for each pattern of probability $u$.
\end{lemma}
\begin{proof}
In order, give each pattern a half-open interval of length $u$ in $[0,1)$. Take the first $\ceil{\log(1/u)}+1$ bits of its midpoint, using terminating expansions when possible \citep{cover06}. The corresponding dyadic interval lies in the assigned interval since its length is at most $u/2$. These words are prefix-free and in order. Suppress unary nodes. Every remaining split tests a prefix and is therefore legal.
\end{proof}

\paragraph{Tasks and outputs.}
An ordered search can reveal which searches are needed next. We call the plan for these dependencies a \emph{template}. Each node, or \emph{slot}, stands for one ordered search. The template is a fixed rooted tree with root depth one. At slot $v$, the outputs on the strict ancestor path determine either an ordered chain $I_v$ of column indices or a dummy task. Its entire output $Z_v(x)$ is the bit pattern $x|_{I_v}$ in chain order, or the fixed symbol $\bot$ for a dummy. It carries no auxiliary information. The full output vector must identify $x$. All children assigned by an answer must be resolved, possibly by inference. A sibling can make an answer predictable but cannot change the task.

For instance, on rows $000,001,010,100$ with columns $s,a,b$, let the root return $s$. For $s=1$ both children return $\bot$. For $s=0$ they return $a$ and $b$. If we learn $a=1$, the second child still returns $b=0$, now without a query.

\paragraph{Two directions.}
For $f\in\{0,1\}^d$, let $s_f$ be the largest $|J|$ for which the projection to $J$ contains $f|_J$ and all its one-bit neighbors. The reference $f$ need not be a row. Put $s=\min_f s_f$. Flip labels according to $f$, a known operation that costs no query. Write $a=s_f$ and $b=s_{\bar f}$ for the zero- and one-centered orders in this orientation. Then
\[
                    \max(a,b)\le\sigma(C)\le a+b .
\]
Indeed, split the coordinates of any projected star by the center's bit and project to each part separately. A nonconstant column ensures $a,b\ge1$.

\begin{lemma}[Common template]\label{lem:template}
For a nontrivial table the height $h$ and number of leaves $L$ can be bounded by
\[
 h\le a+b-1,\qquad
 L\le \binom{a+b-2}{a-1}(b+1)^{a-1}(a+1)^{b-1}.
\]
\end{lemma}
\begin{proof}
\emph{Reserve the slots first.}
For positive budgets $(u,v)$ create a root. If $u>1$, reserve $v+1$ left subtrees with budgets $(u-1,v)$. If $v>1$, reserve $u+1$ right subtrees with budgets $(u,v-1)$. The root address is empty. A slot address records the side and index of each successive child. Start at $(a,b)$, retaining the orientation throughout. A zero budget would preclude any nonconstant column.

\emph{Fill a slot.}
Fix row and column orders. On the assigned rows scan the assigned nonconstant columns in order, inserting each one-set wherever it fits strictly into the chain with sentinels. A rejected set remains ineligible, so the result is maximal. In the answered gap $U=B\setminus A$, discard constants. Each still varying $P$ satisfies at least one line below, since otherwise $A\subsetneq P\subsetneq B$. Prefer the left line in ties.
\begin{center}
\begin{tabular}{llll}
\toprule
Side & Outside witness & Anchor on $U$ & Child budgets\\
\midrule
Left & $y\in A\setminus P$ & $A=0$ & $(u-1,v)$\\
Right & $y\in P\setminus B$ & $B=1$ & $(u,v-1)$\\
\bottomrule
\end{tabular}
\end{center}
For the left columns, start with all rows in $A$ and in order remove each row whose removal preserves coverage by witnesses. Each of the $m$ surviving rows has a private column where it alone is zero among the survivors. If $m>0$, omit one private column. Its row becomes an all-one center with $m-1$ neighbors, so $m\le v+1$.

Assign each left column to its first surviving witness $y$. A zero-centered star in this group on $U$ extends by column $A$ and row $y$. The old rows have anchor zero, while $y$ has anchor one and is zero throughout the group. In particular, if $u=1$, even one varying left column would give a zero-centered two-star with $A$ on $U\cup\{y\}$, a contradiction. For right columns use the same deletion and assignment rule on rows outside $B$ with ones as witnesses. Exchanging bits proves the right bounds. Every used anchor is real because it has an outside witness. Restriction cannot increase the other budget.

\emph{Couple different histories.}
Put witness groups in row order in the reserved slots on their side. Recurse on $U$ with each group's columns. Unused subtrees return $\bot$. At $v=1$ the symmetric argument excludes right groups. Thus all groups fit. The assigned rows at a live slot are exactly the intersection of its strict ancestors' answered gaps. Inductively those answers fix the covers, numbered groups and task, regardless of siblings. Different histories can reuse an address. Each label is recovered or passed to one child, so the outputs identify the row.

The fixed tree ends at $(1,1)$. Each path interleaves $a-1$ left steps with $b-1$ right steps, with at most $b+1$ or $a+1$ choices per step respectively. This gives both bounds.

\end{proof}

The number of slots may grow rapidly with $t$. Paying two questions per slot would lose the main theorem. We next show that only the logarithm of this size matters.

\section{Scheduling searches in reverse}\label{sec:reverse}

Each ordered search may cost two extra queries. Adding two for every slot would charge a row even for answers already forced by earlier ones. Instead, ask which search can be placed \emph{last}. If all the other answers determine its result, that row pays nothing for the last search. Remove the chosen search and ask the same question again. The weights below keep track of which rows have already incurred this cost.

\begin{figure}[ht]
\centering
\includegraphics[width=.97\linewidth]{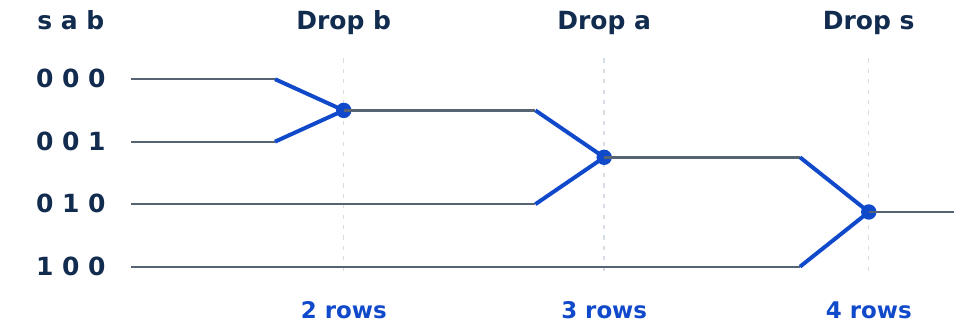}
\caption{Plan from left to right, execute from right to left. Erasing $b$ merges only 000 and 001. Only these rows pay to recover $b$. Erasing $a$ next joins three original rows, then erasing $s$ joins all four. The row 100 pays just once.}
\label{fig:order}
\end{figure}

We choose the order before building the codes. For a remaining ancestor-closed template $J$ with leaves $D(J)$, fix $\alpha>1$ and set
\[
 G(J)=\sum_{\ell\in D(J)}\alpha^{\mathrm{depth}(\ell)},\qquad
 G(\varnothing)=1,\qquad \gamma=\frac{3t\alpha}{\alpha-1}.
\]
At a target $x$, a leaf $\ell$ is \emph{necessary} if another row agrees on the outputs of all other slots in $J$ but gives a different output at $\ell$. Because the ancestors agree, this is a comparison of two answers to the same task. Thus, if $Z_J(x)$ is the vector of slot outputs on $J$, necessity means
\[
     \exists y\in C:\quad Z_{J\setminus\{\ell\}}(y)=Z_{J\setminus\{\ell\}}(x),
     \qquad Z_\ell(y)\ne Z_\ell(x).
\]
Necessity depends only on which answers remain available. In Figure~\ref{fig:order}, read from the right to run the search. If the first answer is $s=1$, the row must be 100. Neither $a$ nor $b$ costs a query on that row. Read from the left to design the search. A merge identifies precisely the rows that need the answer we just erased.

\begin{lemma}[Reverse schedule]\label{lem:reverse}
A template $J_0$ for a class of star number at most $t$ admits, for every positive prior, a tree with $q_T(x)\le\log(1/p_x)+\gamma\log G(J_0)$ for every $x$.
\end{lemma}
\begin{proof}
\emph{Simultaneous necessity.}
At a fixed row $x$, choose a witnessing row for each necessary leaf. Choose one column where that witness differs from $x$ in that leaf's chain. Each witness agrees with $x$ on all the other selected columns because the other leaf outputs and their histories agree. Thus these columns are distinct and exhibit a star. At most $t$ leaves are necessary for $x$ at any one time. As leaves disappear, new ones can become necessary. We need a way to control repeated charges.

\emph{Choosing the next deletion.}
A row that has already paid several times should be expensive to charge again. Two extra bits of search cost correspond to a factor of four in coding weight. We therefore multiply the weight of a row by four each time it joins a merge. The sum of these weights will pay for all rounding costs when we construct the codes.

Initialize $r_x=0$ and $W=\sum_x p_x4^{r_x}=1$. When deleting $\ell$, increase $r_x$ by one exactly where $\ell$ is necessary. Let $\delta_\ell$ be the resulting increase in $W$ and $g_\ell$ the drop in $G$. Then
\[
 \sum_{\ell\in D(J)}\delta_\ell\le 3tW,\qquad
 \sum_{\ell\in D(J)}g_\ell\ge (1-1/\alpha)G(J).
\]
The first inequality uses the bound on how many searches can be necessary at once. A newly exposed parent replaces only $1/\alpha$ of the deleted term, as does the empty template at the root. Minimize $\delta_\ell/g_\ell$. Then $\delta_\ell/W\le\gamma g_\ell/G(J)$, so $WG^\gamma$ never increases by $(1+\gamma u)(1-u)^\gamma\le1$ on $[0,1]$. Thus $W_{\mathrm{end}}\le G(J_0)^\gamma$.

\emph{A transcript invariant.}
Index the deletion sequence so that $J^{(m)}=J_0$, $J^{(0)}=\varnothing$ and deletion of $\ell_i$ takes $J^{(i)}$ to $J^{(i-1)}$. Executing $\ell_1,\ldots,\ell_m$ respects ancestry since every strict ancestor of the deleted leaf $\ell_i$ remains in $J^{(i-1)}$. For a fixed tie-breaking rule and any positive coding distribution, after step $i$ the version space on target $x$ is exactly
\[
          V_i(x)=\{y\in C: Z_{J^{(i)}}(y)=Z_{J^{(i)}}(x)\}.
\]
This holds at $i=0$ with empty transcript and $V_0(x)=C$. Assuming it at $i-1$, the rows in $V_{i-1}(x)$ lie in the same ancestor gaps of $\ell_i$, hence in its assigned set. Its chain stays nested on this smaller space. If the output is fixed, including $\bot$, no probe is made. Otherwise use the deterministic ordered code for this version space. Within it, equal patterns follow identical queries and answers, and distinct patterns reach different leaves. Thus two rows share the transcript through step $i$ exactly when they shared it before and have the same slot output. This proves the invariant. In particular,
\[
 \ell_i\text{ necessary for }x\text{ at deletion}
 \iff V_i(x)\subsetneq V_{i-1}(x)
 \iff \text{step }i\text{ asks a query on }x .
\]

\emph{Paying the rounding costs.}
The computed $r_x$ is now fixed before any code is chosen. Set
\[
                \pi_x=\frac{p_x4^{r_x}}{W_{\mathrm{end}}}.
\]
Condition $\pi$ on the version space before each search. For the realized patterns,
\[
 u_i=\frac{\pi(V_i(x))}{\pi(V_{i-1}(x))},\qquad
 \prod_{i=1}^{m} u_i=\frac{\pi(V_m(x))}{\pi(C)}=\pi_x.
\]
Inferred outputs have $u_i=1$. Summing Lemma~\ref{lem:order} over the $r_x$ actual searches gives
\[
 q_T(x)\le \log(1/\pi_x)+2r_x
          =\log(1/p_x)+\log W_{\mathrm{end}}.
\]
The factor four cancels the two-question allowance each time it is incurred.
\end{proof}

\paragraph{Completing the upper bound.}
Take $a=s=\min_f s_f$, $b\le t$ as in Section~\ref{sec:tasks}. Lemmas~\ref{lem:template} and~\ref{lem:reverse} give $R(C)\le\gamma\log G$ with
\begin{equation}\label{eq:signed}
 \log G\le (s+t-1)\log\alpha+s+t-2+(s-1)\log(t+1)+(t-1)\log(s+1).
\end{equation}
Indeed $G\le\alpha^h L$. By concavity $s\log(t+1)\le t\log(s+1)$, so minimizing over integer bases gives $R(C)\le B(t,s)$. Any orientation gives $B(t,t)$, proving Theorem~\ref{thm:cost}. Base two gives $12t^2(\log(t+1)+2)$. Taking $\alpha=1+\ceil{\log(t+1)}$ gives $(6+o(1))t^2\log t$ as $t\to\infty$.

\begin{algcor}
With rational weights of total bit length $\beta$, one can attain overhead $B(t,\min\{2s,t\})$ in time polynomial in $|C|,d,\beta$, without knowing $t$, $s$ or an optimal orientation.
\end{algcor}
\begin{proof}
Start with any orientation. Each left turn adds an arm to a zero-centered star below it. A right cover of size $m$ gives $m-1$ arms. Flip the coordinates of a largest exposed zero-centered star and rebuild. If its order exceeds $2s$, the flip decreases Hamming distance to every optimal orientation, since the agreeing coordinates alone witness a star there of order at most $s$. Thus one of $d+1$ trials suffices. Appendix~\ref{app:algorithm} gives the certificates and integer implementation.
\end{proof}

\paragraph{Scope of the argument.}
For tasks with the same transcript invariant, at most $b$ simultaneous necessities and local cost at most $\log(1/u)+c$, update by $2^c$ instead of four. The same proof replaces $3t$ by $(2^c-1)b$ in $\gamma$.

\paragraph{Origin of the logarithm.}
The template has $O(t)$ levels with $O(t)$ choices at each step. Consequently $\log G=O(t\log(t+1))$. The other factor $t$ comes from the bound on how many searches can be necessary at once. Appendix~\ref{app:reuse} explains how sharing slots improves this bound and why charging each large branching step separately can fail. Appendix~\ref{sec:packing} gives sufficient conditions for quadratic and linear bounds in terms of disjoint answer cells.

\section{Finding the panel can cost as much as checking it}\label{sec:lower}

The six-component example charges us for checking every possible fault. Can it also cost that much just to find the right components to check? Consider three panels of eight lights. Only one panel is powered. Up to two of its lights may be broken. All lights on the other panels are dark.

A dark light gives an ambiguous answer. It could belong to an unpowered panel, or it could be a broken light on the powered one. Even two dark lights on a panel leave both possibilities open. Now suppose the powered panel has exactly one fault. Every light on it must be checked. Flipping its one dark light repairs it, while flipping any lit light adds a second fault. Both changes give legal alternatives.

\begin{figure}[ht]
\centering
\includegraphics[width=.94\linewidth]{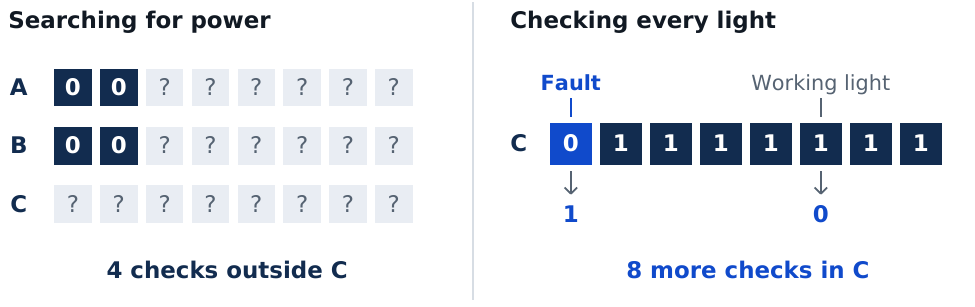}
\caption{The same case costs $4+8$ checks. On the left, 0 means dark and ? means untested. On the right, the two arrows show alternative diagnoses if just one light changes. Any of the eight lights can change alone.}
\label{fig:panels}
\end{figure}

Figure~\ref{fig:panels} shows one order of inspection. A learner might interleave the panels to avoid paying both costs. The proof waits to name the powered panel until two other panels have already absorbed four checks. That choice works against \emph{every} order.

\begin{proof}
\emph{Lower bound in Theorem~\ref{thm:cost}.}
Use $m\ge2$ panels of $t$ lights, with at most $k\ge1$ faults in the active panel, where $m(k+1)-1\le t$. Call this table $C_{t,m,k}$. Put
\[
 N=m\sum_{i=0}^k\binom ti,\qquad N_-=m\binom t{k-1},\qquad D=t+(m-1)k .
\]

\emph{Why the star number stays at $t$.}
A nonzero projected row has neighbors only in its own panel or at zero. For zero to occur, some panel must retain at most $k$ coordinates. Each other panel contributes at most $k+1$ unit neighbors, since a single surviving light requires all other retained lights in that panel to fail. Thus zero has degree at most $m(k+1)-1$. A fully retained intact panel gives a $t$-star.

\emph{Why one row pays twice.}
Return a dark reading to each check up to the first time $m-1$ panels have each had at least $k$ distinct lights tested. Before then, at least two panels have fewer than $k$ tests each. Either can be active with exactly $k-1$ faults covering its tested positions, so this prefix exists. At that first time the remaining panel still has fewer than $k$ tests. Complete it to such a row. All $t$ one-bit changes inside it remain legal. Its path therefore contains $t$ distinct local queries, including any already made there, and at least $(m-1)k$ elsewhere.

Under the uniform prior this proves redundancy at least $D-\log N$. Concentrating mass uniformly on the $N_-$ rows with exactly $k-1$ faults and taking the positive remaining mass to zero gives $D-\log N_-$. With $k=1$ this recovers the single-fault bound. For growing $t$, take $k=\floor{\sqrt{2t/\log t}}$ and $m=\floor{(t+1)/(k+1)}$. Then $2t-D=t/(k+1)+O(k)$ and $\log N\le\log(m(k+1))+k\log(et/k)$. Each loss is at most $(1/\sqrt2+o(1))\sqrt{t\log t}$, proving the stated asymptotic lower bound even for the uniform prior.
\end{proof}

\paragraph{A finite separation.}
For $t=74,m=25,k=2$, give each one-fault row weight 512 and every other row weight one. The total weight is $1{,}014{,}750<2^{20}$. Some one-fault row costs at least 122 queries, giving redundancy strictly above $122+9-20=111=3t/2$. Equivalently, integer deadlines 121 on the one-fault rows and 130 elsewhere have Kraft sum $1{,}014{,}750/2^{130}<2^{1-3t/2}$ but cannot be met.

\paragraph{Where the search stops.}
Probe $k$ distinct lights per panel. At the first lit answer, finish that panel. If all probes are dark, every fault has been used up, so $m-1$ further probes suffice. This matches $D$. Appendix~\ref{app:panels} gives a prior-dependent strategy and proves $R\le2\sigma$ under repeated products, complementation and disjoint activation of the specified tables.

\section{Worst-case depth as the pool grows}\label{sec:pool}
The preceding bound compares a target with its prior. We now count how many targets a pool can hold. The link is simple. If there are $n$ rows, a binary tree needs depth at least $\log n$ somewhere. With a uniform prior our upper bound costs only a constant more for fixed $t$. So it suffices to get the exponent of the row count right.

Let $M_t(d)$ be the maximum size of a binary table on $d$ columns of star number at most $t$. Write $Q_t(d)$ for the largest optimal worst-case depth over those tables. For fixed $t$, Theorem~\ref{thm:cost} leaves a purely extremal question, since
\[
       \log M_t(d)\le Q_t(d)\le\log M_t(d)+\K .
\]
The lower bound counts leaves. The upper bound uses the uniform prior.

\begin{theorem}[Pool size]\label{thm:pool}
For fixed $t\ge1$ and $k=\floor{t/2}$, a constant $c_t\in(0,\infty)$ exists with
\[
        M_t(d)=(c_t+o(1))\binom{d}{k},
        \qquad Q_t(d)=k\log d+O_t(1).
\]
With an additional VC dimension bound $1\le v\le t$ the leading coefficient for depth is $\min(v,k)$.
\end{theorem}

\paragraph{The first change of slope.}
At $t=2$ the even bound is $2d$ and a cycle of $2d$ rows attains it for $d\ge2$. At $t=3$ a cycle times a free bit is optimal, giving $M_3(d)=4(d-1)$ for $d\ge3$ and $c_3=4$. A square forces four chains of differences. Without a square, degree-three vertices must be independent, or a projection gives a four-star. Counting edges then forces a deletion losing at most four rows (Appendix~\ref{sec:examples}). A fourth arm permits two independent cycles and doubles the depth coefficient.

\begin{center}
\begin{tabular}{clll}
\toprule
Star bound & Example on the pool & Worst depth $Q_t(d)$ & Pointwise overhead $K_t^*$\\
\midrule
$1$ & Two rows & $1$ & $1$\\
$2$ & One cycle & $\log d+O(1)$ & $2$\\
$3$ & Cycle and one bit & $\log d+O(1)$ & $[3,16-\log 3]$\\
$4$ & Two cycles & $2\log d+O(1)$ & $[4,68]$\\
\bottomrule
\end{tabular}
\end{center}
The examples witness the order of growth of the pool problem. The last column takes a separate supremum over all tables and priors. For instance, the example proving $K_2^*\ge2$ needs just the origin and two unit vectors, with the prior concentrated near the origin.

\subsection{Why an odd star bound is harder}
The VC dimension $\VC(C)$ is the largest number of coordinates on which all binary patterns occur. Since shattering supplies every projected neighbor of a center, $\VC(C)\le\sigma(C)$. A direct application of Sauer--Shelah \citep{sauer72,shelah72} would give exponent $t$. The following counting argument immediately halves the exponent for even $t$. For odd $t$ we need to exploit how different regions of the graph constrain each other.
\paragraph{Projection and section.}
The one-inclusion graph $G(C)$ has vertex set $C$ and one undirected edge for each pair at Hamming distance one. Write $e(C)$ for its size in edges and $e_i(C)$ for the number in direction $i$. The maximum degree over all projected graphs equals $\sigma(C)$ \citep{hanneke2015star}. The unprojected graph alone cannot give a growth bound of this kind. The even-parity class has no edges, but deleting one coordinate leaves the entire smaller cube. A \emph{section} fixes a pattern on some coordinates before deleting them. Both operations preserve an upper bound on the star number.

\begin{lemma}[Two one-inclusion counts]\label{lem:graph}
Deleting coordinate $i$ leaves exactly $|C|-e_i(C)$ distinct rows. If $\VC(C)\le k$, then $e(C)\le k|C|$.
\end{lemma}
\begin{proof}
The two-row fibers of the deletion are exactly the edges in direction $i$. For the second assertion we recall the argument of \citet[Lemma 2.4]{haussler94one}. Split at one coordinate and let $C_0,C_1$ be the two sections, $U=C_0\cup C_1$, $I=C_0\cap C_1$. Edges within the sections contribute at most $e(U)+e(I)$, since every edge counted twice lies in $I$. The other edges contribute $|I|$. We have $\VC(U)\le k$, and a set shattered in $I$ can be enlarged by the splitting coordinate, so $\VC(I)\le k-1$ when $I$ is nonempty. Induction on the number of coordinates gives at most
$k|U|+(k-1)|I|+|I|=k|C|$ edges. The empty class and VC dimension zero are immediate.
\end{proof}

Take a maximum class with $n=M_t(d)$ rows. Maximum degree at most $t$ implies $\sum_i e_i(C)\le tn/2$, so some deletion loses at most $tn/(2d)$ rows. For $t=2k$ this gives
\[
     \frac{M_{2k}(d)}{\binom{d}{k}}\le
     \frac{M_{2k}(d-1)}{\binom{d-1}{k}}\qquad(d>2k).
\]
At $t=2k+1$ the same argument pays another $n/(2d)$ at every step. Over many deletions the normalized bound can grow like $\sqrt d$. We will find one cheap direction even when the \emph{average} direction is too expensive.

\subsection{A direction with small deletion loss}\label{sec:deletion}
All balls use shortest-path distance in the one-inclusion graph. In particular, a ball stays inside the connected component of its center.

\begin{lemma}[Support of a ball]\label{lem:support}
Fix a center $x\in C$ and let $J$ contain exactly the coordinates on which some row of the radius-$R$ ball about $x$ differs from $x$. Then $|J|\le \sigma(C)R$.
\end{lemma}
\begin{proof}
For each row $y$ of the ball let $D_y=\{i:y_i\ne x_i\}$. A path of length at most $R$ from $x$ to $y$ gives $|D_y|\le R$. Choose an inclusion-minimal subfamily covering $J$. Each chosen set has a private coordinate outside every other chosen set. On these coordinates $x$ and the chosen rows give a star. Thus at most $\sigma(C)$ sets, each of size at most $R$, suffice.
\end{proof}

\begin{figure}[htbp]
\centering
\includegraphics[width=.96\linewidth]{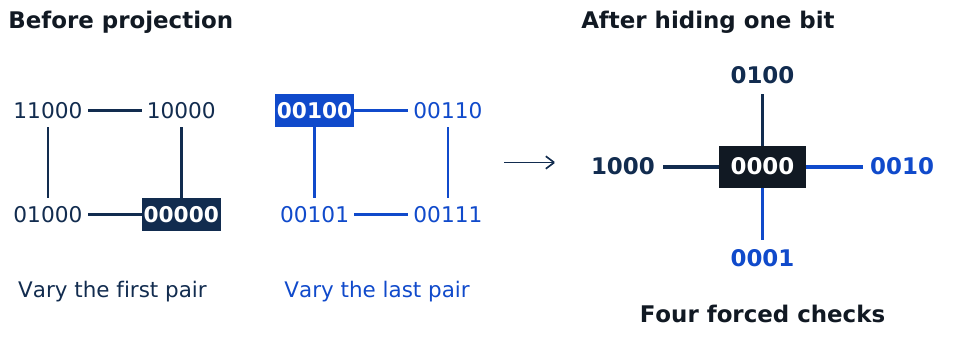}
\caption{Two squares force a four-arm star. Hide the middle bit. The highlighted rows 00000 and 00100 both become 0000. The first square supplies two neighbors and the second supplies the other two. Only the center and its immediate neighbors are shown on the right.}
\label{fig:join}
\end{figure}

A rich ball limits what can happen far away. Suppose we can vary a set of coordinates freely inside the ball. Could a distant part of the table also vary a disjoint set freely? Hiding the coordinates that separate the two regions would bring their neighbors together at one center (Figure~\ref{fig:join}). For $J\subseteq[d]$ and $B=[d]\setminus J$, write $C_u=\{y|_B:y\in C,\ y|_J=u\}$ for the section at $u$.

\begin{lemma}[Shattering in a section]\label{lem:join}
Suppose $\sigma(C)\le2k+1$. If some rows agree on $B$ and shatter $k+1$ coordinates of $J$, then every nonempty $C_u$ has VC dimension at most $k$. In particular,
\begin{equation}\label{eq:outside}
 \sum_{i\in B} e_i(C)=\sum_u e(C_u)\le k|C|.
\end{equation}
\end{lemma}
\begin{proof}
Let $S\subseteq J$ be the shattered set and $b_0$ the common pattern on $B$. Suppose $C_u$ shatters $T\subseteq B$ of size $k+1$. Project to $S\cup T$, with the coordinates of $S$ first. Consider the center
\[
       (u|_S,\ b_0|_T).
\]
The section supplies this center and every single flip on $T$. The original rows supply every single flip on $S$, since they realize \emph{all} patterns on $S$ while fixing $T$ to $b_0|_T$. This gives a star of size $2k+2$. Each edge in a direction of $B$ lies in exactly one section. Summing Lemma~\ref{lem:graph} over the sections proves \eqref{eq:outside}.
\end{proof}

The two highlighted rows coincide only after projection. We need agreement on $S$, not on all of $J$. Shattering guarantees that agreement for \emph{any} section we choose. Thus the same ball limits the density of every section.

The next lemma handles both possibilities. If the ball is rich, we average only over directions it leaves untouched. If no ball is rich, we count edges locally. In the second case we have to pay for edges that leave a ball as well as those that stay inside it.

\begin{lemma}[Directional deletion]\label{lem:direction}
Let $t=2k+1$, $k\ge1$, $n=|C|$ and $\sigma(C)\le t$. For every integer $R\ge1$ with $tR<d$,
\begin{equation}\label{eq:key}
    \min_i e_i(C)
       \le \frac{kn}{d}
          \max\left\{\frac{1}{1-tR/d},\ n^{1/R}\right\}.
\end{equation}
\end{lemma}

\begin{proof}
\emph{Some radius-$R$ ball shatters $k+1$ coordinates.}
Take $J$ from Lemma~\ref{lem:support}. All rows of the ball agree off $J$, so Lemma~\ref{lem:join} bounds the total number of edges in the $d-|J|$ remaining directions by $kn$. At least one such direction costs at most $kn/(d-tR)$ rows.

\emph{Every radius-$R$ ball has VC dimension at most $k$.}
Work in the subgraph induced by the rows still present, initially all of $C$. Around any remaining vertex let $B_i$ be the radius-$i$ ball in this subgraph. It is contained in the corresponding ball of the original graph. Since $|B_0|=1$ and $|B_R|\le n$, some $0\le i<R$ satisfies
\[
                 |B_{i+1}|\le n^{1/R}|B_i|.
\]
Remove $B_i$, but count edges in the ball one step larger. An edge leaving $B_i$ may escape the smaller count. It cannot escape $B_{i+1}$, since either endpoint is at most one step farther from the center than the other. By Lemma~\ref{lem:graph} at most $k|B_{i+1}|\le k n^{1/R}|B_i|$ edges are lost. Continue until no rows remain. Each edge is lost once, at the first removal that touches it. Hence $e(C)\le k n^{1+1/R}$. Averaging over all $d$ coordinates gives the other term in \eqref{eq:key}.
\end{proof}

\paragraph{Why average only over untouched directions?}
Take the product of a three-cube and the cycle that flips 13 coordinates in order twice. Its star number is five (Appendix~\ref{sec:examples}). Its 208 vertices all have degree five, so there are 520 edges. A proposed global bound of $2\cdot208$ would already fail. Yet deleting a cycle coordinate loses just 16 rows, compared with 104 for a cube coordinate. The radius-three ball at zero shatters the cube and touches only the first three and last three cycle directions. The other seven directions are exactly where the first case tells us to look.

\subsection{Why the normalized maximum converges}
\begin{proof}
\emph{Completion of Theorem~\ref{thm:pool}.}
Fix $t\ge2$ and put $F(d)=M_t(d)/\binom{d}{k}$. The even case already gives monotonicity. For odd $t$, take $R=\ceil{\sqrt{d\ln d}}$, where $\ln$ is the natural logarithm. For large $d$ we have $tR<d$. By Sauer--Shelah, $n=M_t(d)=O_t(d^t)$, so
\[
     tR/d=O_t(\sqrt{\ln d/d}),\qquad
     n^{1/R}=\exp((\ln n)/R)=1+O_t(\sqrt{\ln d/d}).
\]
Lemma~\ref{lem:direction} supplies a deletion losing at most $(kn/d)(1+\eta_d)$ rows for some $0\le\eta_d=O_t(\sqrt{\ln d/d})$. Divide the surviving row bound by the binomial coefficients. For all sufficiently large $d$,
\[
 \frac{F(d)}{F(d-1)}
 \le \frac{d-k}{d-k-k\eta_d}
 = \frac{1}{1-z_d},\qquad z_d=\frac{k\eta_d}{d-k}.
\]
In particular $z_d=O_t(\sqrt{\ln d}/d^{3/2})$. For large $d$, $\sqrt{\ln d}\le d^{1/4}$, so $\sum_d z_d$ converges by comparison with $\sum_d d^{-5/4}$. Choose $d_0$ so that $z_d\le1/2$ beyond $d_0$. Then
\[
       P_d=\prod_{j=d_0+1}^{d}(1-z_j)^{-1}
       \quad\text{satisfies}\quad
       0\le\ln P_d\le2\sum_{j>d_0}z_j<\infty .
\]
Here $-\ln(1-z)\le2z$ on $[0,1/2]$. Thus $P_d$ increases to a finite $P_\infty\ge1$. Dividing the ratio bound by $P_d/P_{d-1}$ gives $F(d)/P_d\le F(d-1)/P_{d-1}$. This nonnegative sequence converges to some $\lambda$, so $F(d)\to c_t=\lambda P_\infty$. For even $t$ use $P_d=1$.

For positivity, partition the coordinates into $k$ nearly equal blocks and choose a prefix of ones independently on each. The projection of each block is again a prefix chain, so its maximum degree is at most two. Degrees add in the product. This gives at least $(1+\floor{d/k})^k$ rows at star number at most $2k$. Since $\binom{d}{k}\le d^k/k!$, we have $c_t\ge k!/k^k>0$. The same construction with $\min(v,k)$ blocks has VC dimension $\min(v,k)$, matching the exponent obtained by intersecting the star and Sauer--Shelah bounds. When $t=1$, any three distinct rows would project onto at least three corners of a square, so $M_1(d)=2$ for $d\ge1$. Finally, the depth bounds at the start of this section complete the proof.
\end{proof}

Appendices~\ref{app:growth} and~\ref{sec:examples} give finite estimates and examples with prescribed VC dimension and star number.

\section{Open problems}
The star number gives an exact criterion for bounded overhead. The next question is how much of that overhead comes from discovering \emph{which} labels matter.
\textbf{1. Can we prove $\K=O(t^2)$?}
The bound $B(t,t)$ counts all reserved positions. Height $O(t)$ and $2^{O(t)}$ leaves would suffice. Appendix~\ref{app:reuse} shows how the count can overestimate the cost even on a cube times a chain.

\textbf{2. Is $\K=\Theta(t)$?}
The panel examples force a coefficient of at least two. Can a table outside the family in Appendix~\ref{app:panels} exceed this coefficient? By the product identity there, even one finite example would raise the asymptotic lower bound.

Both questions assume truthful replies. With independent flips of fixed probability $\eta\in(0,1/2)$, even allowing error $1/3$ per target, recovering a uniform $t$-bit row takes $\Omega_\eta(t\log t)$ queries in expectation (Appendix~\ref{app:noise}).

\paragraph{Acknowledgments.}
The authors used GPT-6 in Codex for problem formulation, proof development, computational checks, figures and writing, and take responsibility for the entire paper.
\bibliography{refs}
\appendix
\section{Small star numbers}\label{app:small}

\subsection{VC dimension one and the exact two-star bound}

Any three rows project to three corners on a pair of coordinates. First split one from two, then separate the latter pair. Hence $K_1^*=1$, with the lower bound obtained by putting nearly all mass on one of two rows. More generally the origin and the $t$ unit vectors show $\K\ge t$.

\paragraph{A search tree on the rows.}
Suppose $\VC(C)\le1$. Take an inclusion-minimal separating set $J$ on $n\ge2$ rows. Deleting any $j\in J$ merges two rows, so choose a pair differing on $J$ exactly at $j$. Join these pairs on the $n$ projected rows. The resulting $|J|$ edges form a forest. A cycle would flip each of its coordinates an even number of times, whereas every chosen direction appears only once. If the forest has $c$ components, $|J|=n-c$. Sauer--Shelah gives $n\le1+|J|$, hence $c=1$. Deleting the edge assigned to $j$ leaves two components. The bit $j$ is constant on each, with opposite values across the cut. Compare the tree representation of \citet{bendavid15}.

If there are $L\ge3$ leaves, keep just the pendant directions. The internal vertices form a connected subtree, hence project to one center. Each leaf differs there on its own pendant coordinate alone, so $L\le t$. Walk from any leaf to the first vertex of degree at least three. Ask the last edge on that walk. The leaf side is a path, possibly a singleton. On the other side only the branching vertex loses degree, and it still has degree at least two. Thus the remaining tree has exactly $L-1$ leaves. After at most $L-2$ probes the candidates form a path. Every cut between consecutive vertices is an available question. If the path has mass $W$, ordered search costs at most $\log(W/p_x)+2\le\log(1/p_x)+2$. This proves the sharp bound $t$ on redundancy for VC dimension at most one, using the unit-vector example and treating $t=1$ as above.

\paragraph{The order on either side.}
Suppose now $\sigma(C)\le2$. Each answer to any nonconstant question leaves VC dimension at most one. Otherwise the other side supplies a row matching a corner of a shattered square, producing a three-star with the split column. Thus each side admits the path order just proved. Moreover, if a column isolates $x$ on a side, we can put $x$ first. For a side of size at most two the endpoint claim is immediate. Otherwise apply the minimal separating set construction to the other rows. Their projection already has $|J|+1$ rows, so $x$ coincides with one projected vertex. Add the isolating column to attach $x$ to it. A branch would give a three-star, so the result is a path with $x$ at an endpoint.

\paragraph{Choosing the first question.}
Discard constant columns and stop on a singleton. If a balanced column exists, ask it. Otherwise call the side of probability greater than $1/2$ heavy. Choose two heavy sides $A,B$, allowing repetition, minimizing $|A\cap B|$. Their intersection has positive mass. If it contains two distinct rows, let $D$ be the heavy side of a column separating them. If $D$ missed $A\setminus B$, then $A\cap D$ would be a nonempty proper subset of $A\cap B$, contradicting minimality. This already excludes $A=B$ in this case. Similarly $D$ meets $B\setminus A$. Hence membership in $A,B,D$ exhibits $111,110,101,011$, a contradiction. Thus $A\cap B=\{x\}$. Take $p(A)\le p(B)$ and ask the column for $A$. We have
\[
                  2p(A)-p_x\le p(A\cup B)\le1 .
\]
Use $B$ to put $x$ first in the order on $A$.

\paragraph{Fitting the code on each side.}
Use the original masses, without conditioning. In each side's path order set $\ell_u=\floor{\log(1/p_u)}+1$ and $s_u=2^{-\ell_u}\le p_u$. Starting at $e=0$, give row $u$ the interval
\[
        [a_u,a_u+s_u),\qquad a_u=s_u\ceil{e/s_u},
        \qquad e\ \leftarrow\ a_u+s_u .
\]
The alignment gap is in $[0,s_u)$ and vanishes for the first row. Thus each light or balanced side fits in $[0,1)$ since its total length including gaps is at most twice its mass. In the heavy side the first row is $x$, so the endpoint is bounded by $p_x+2(p(A)-p_x)\le1$. The half-open convention allows an endpoint of one. Each interval is exactly a dyadic cylinder of depth $\ell_u$. Their disjointness gives a prefix code and their order makes every branching cut a path-edge question. Suppressing unary nodes only shortens the code. With the first query included, $q(u)\le1+\ell_u\le\log(1/p_u)+2$, proving $K_2^*=2$.

\subsection{Numerical bounds for three and four stars}
Fix an orientation with zero and one budgets $a,b$. For $t\ge2$, put $h=\min(t,a+b)$ and define
\[
 F_t(a,b)=
 \begin{cases}
 0 & \min(a,b)=0,\\
 h & \min(a,b)=1,\\
 2+h-\log h+F_t(a-1,b)+F_t(a,b-1) & \min(a,b)\ge2.
 \end{cases}
\]
We prove $R(C)\le F_t(a,b)$ by induction on $a+b$. A zero budget forces a constant table, and a budget of one rules out a shattered pair. In the latter case use the VC-one bound with star limit $h$. For the recursive case, keep the current orientation and search the maximal column chain of Lemma~\ref{lem:template}. In its gap assign default zero on the left and one on the right. Use the minimal cover of deviation sets described in Appendix~\ref{sec:packing}. With the star bound $h$ in place of $t$, at most $h$ queries are needed, including the case of an inferred final deviation.

\paragraph{A deviation.}
At each step choose a remaining set covering the greatest surviving mass. The successive newly covered sets along the default path are disjoint, with nonincreasing mass because all remaining sets can only shrink. Thus a first deviation at position $i$ has conditional probability $u_i\le1/i$ within the gap. Its cost beyond its information is at most
\[
       \min(i,h)+\log u_i\le\min(i,h)-\log i\le h-\log h.
\]
Indeed $i-\log i$ is nondecreasing at positive integers since $\log(1+1/i)\le1$. For $i>h$ use $\log i\ge\log h$.

At a deviation, order the anchor and deviating column so that all surviving rows have pattern $01$ and the outside witness $y$ has $10$. Group the remaining columns by their bit on $y$. The zero group loses one unit of zero budget using the first anchor and $y$. The one group loses one unit of one budget using the second. Recover the first group's distinct patterns with masses summed over their rows, then recover the other group conditionally. The information costs telescope, giving the recurrence including the chain overhead of two.

\paragraph{All defaults.}
A surviving row matching every retained default matches every default because the union of deviation sets is unchanged. Its pattern is unique, so this branch incurs no recursive cost. Its excess beyond the chain's two-question allowance is at most $h$, even if its information is zero. For $u,v\ge1$ the recursion gives $F_t(u,v)\ge\min(t,u+v)$ by induction. In fact each child in an interior step contributes at least $h-1$, and $2(h-1)\ge h$ for $h\ge2$. This proves the induction and shows that the two child allowances in the displayed recurrence already cover this terminal branch.

\paragraph{Starting with a shattered pair.}
If two columns are shattered, ask both. In each resulting cell take witnesses $y,z$ from the two adjacent cells and orient the other columns so $y$ is zero. On columns where $z$ agrees with $y$, a zero-centered star extends by both queried columns and both witnesses, so the budgets are at most $(t-2,t)$. Where they disagree, a zero star extends using $y$ and a one star using $z$, giving $(t-1,t-1)$. These extensions need only be stars in the original class, allowing mixed centers. Identify both projections in succession. Without a shattered pair the VC-one argument suffices. Thus
\[
 \K\le\max\{t,2+F_t(t-2,t)+F_t(t-1,t-1)\}.
\]
At $t=3$, the two terms added to 2 are $3$ and $11-\log 3$. At $t=4$, $F_4(2,2)=10$ and $F_4(2,3)=18$, giving $F_4(2,4)=26$ and $F_4(3,3)=40$. These are upper bounds, with sharpness open.

\section{Growth on a finite pool}\label{app:growth}
Recall that $M_t(d)$ is the largest number of distinct rows on $d$ columns with star number at most $t$. We give explicit finite versions of the asymptotic bounds in Section~\ref{sec:pool}.
\begin{theorem}[Growth under a star bound]\label{thm:main}
For $k\ge1$ and $d\ge t$, the following bounds hold at $t=2k$ and $t=2k+1$, respectively:
\begin{align}
 M_{2k}(d)&\le \frac{4^k}{\bin{2k}{k}}\bin{d}{k},\label{eq:even}\\
 M_{2k+1}(d)&\le
 \min\left\{2\sqrt{d-k},\,256k^2\sqrt{1+\ln k}\right\}\bin{d}{k}.\label{eq:odd}
\end{align}
For every fixed $t\ge1$, $M_t(d)=\Theta_t(d^{\lfloor t/2\rfloor})$ as $d\to\infty$. The lower bound holds with $\VC(C)=\sigma(C)=t$.
\end{theorem}

\paragraph{What averaging gives.}
Put $n=|C|$. The degree bound gives $e(C)\le tn/2$. Deleting a least frequent direction from a maximum class yields
\begin{equation}\label{eq:basic}
 M_t(d)\left(1-\frac{t}{2d}\right)\le M_t(d-1),\qquad d>t .
\end{equation}
At $d=t$ the whole cube is admissible, so $M_t(t)=2^t$. For $t=2k$, iterating the reciprocal retention factors gives
\[
 M_{2k}(d)\le 4^k\prod_{j=2k+1}^d\frac{j}{j-k}
 =4^k\frac{\binom{d}{k}}{\binom{2k}{k}} .
\]
For $t=2k+1$ put $F(d)=M_t(d)/\binom{d}{k}$. Since $\binom{d-1}{k}/\binom{d}{k}=(d-k)/d$, equation~\eqref{eq:basic} gives
\[
 F(d)\le F(d-1)\frac{d-k}{d-k-1/2}.
\]
To bound the starting value, put $b_k=\binom{2k+1}{k}$. We have $b_0=1$ and
\[
 \frac{b_{k+1}}{b_k}=\frac{2(2k+3)}{k+2}
 \ge4\sqrt{\frac{k+1}{k+2}},
\]
since $(2k+3)^2-4(k+1)(k+2)=1$. Hence $b_k\ge4^k/\sqrt{k+1}$ and $F(2k+1)\le2\sqrt{k+1}$. For $a>1$, $(a-1/2)^2=a(a-1)+1/4$. Squaring the recurrence yields
\[
 F(d)^2\le4(k+1)\prod_{a=k+2}^{d-k}\frac{a}{a-1}=4(d-k).
\]
Thus, including the empty product at $d=2k+1$,
\begin{equation}\label{eq:rough}
 F(d)\le2\sqrt{d-k}.
\end{equation}
We use this only up to a cutoff and to control $\ln M_t(d)$ above it.

\subsection{Summing the deletion losses}\label{sec:sum}
We now prove the uniform part of \eqref{eq:odd}. A term tending to zero in the exponent of the one-step bound would not suffice. The normalized losses must be summable as the dimension increases, with a total bounded independently of $k$.

\paragraph{Choosing a radius.}
Recall that $F(d)=M_{2k+1}(d)/\binom{d}{k}$. Set
\[
 L=1+\ln k,\qquad D=\ceil{1024 k^4 L}.
\]
The ceiling adds less than one, so $1024k^4L\le D\le1025k^4L$. Since $\ln L=\ln(1+\ln k)\le\ln k$,
\[
 \ln D\le \ln1025+4\ln k+\ln L\le7+5\ln k\le7L .
\] Up to $D$ use \eqref{eq:rough}. Above $D$, we balance $tR/d$ in the first case of Lemma~\ref{lem:direction} against $(\ln n)/R$ in the second. For $d>D$ take
\[
     R=\ceil{\sqrt{d\ln d}},\qquad u=\frac{tR}{d}.
\]
Here $\sqrt{d\ln d}\ge9$ gives $R\le(10/9)\sqrt{d\ln d}$. Since $(\ln x)/x$ decreases for $x>e$,
\[
 k^2\sqrt{\frac{\ln d}{d}}\le k^2\sqrt{\frac{\ln D}{D}}
 \le k^2\sqrt{\frac{7L}{1024k^4L}}=\frac{\sqrt7}{32}.
\]
Combining this with $t=2k+1\le3k$ gives
\begin{equation}\label{eq:radius}
 u\le \frac{10}{3}k\sqrt{\frac{\ln d}{d}}
   \le \frac{10\sqrt 7}{96k}<\frac13.
\end{equation}
For an extremal class of size $n$, \eqref{eq:rough} gives $n\le2d^{k+1/2}\le d^{2k+1}$ in this range. Since $R^2\ge d\ln d$, we obtain
\[
 \frac{\ln n}{R}\le\frac{t\ln d}{R}\le\frac{tR}{d}=u,\qquad
 n^{1/R}\le e^u\le(1-u)^{-1}.
\]
The last inequality uses $-\ln(1-u)\ge u$. Thus both terms of the maximum in Lemma~\ref{lem:direction} are bounded by $(1-u)^{-1}$. In either case we can delete a coordinate and retain at least $n(1-k/[d(1-u)])$ rows.

\paragraph{Normalization.}
The projected class still has star number at most $t$. Dividing the resulting recurrence by the binomial coefficient gives the exact comparison
\begin{equation}\label{eq:norm}
 \frac{F(d)}{F(d-1)}
 \le \frac{d-k}{d-k/(1-u)}
 =\frac1{1-z_d},\qquad
 z_d=\frac{k u}{(d-k)(1-u)} .
\end{equation}
This cancels the leading loss $k/d$. We have $d>1024k^4L\ge1024k$, so $d/(d-k)\le1024/1023$. Also $(1-u)^{-1}\le3/2$. Multiplying these bounds by $ku/d$ using \eqref{eq:radius} yields
\[
 z_d\le \frac{5\cdot1024}{1023} k^2\frac{\sqrt{\ln d}}{d^{3/2}}<\frac1d.
\]
Indeed $(5\cdot1024/1023)(\sqrt7/32)<1$. Therefore $z_d<1/d<1/1024$. The logarithmic loss satisfies
\[
 -\ln(1-z_d)\le\frac{z_d}{1-z_d}
 \le 5\left(\frac{1024}{1023}\right)^2 k^2\frac{\sqrt{\ln d}}{d^{3/2}}
 \le 6k^2\frac{\sqrt{\ln d}}{d^{3/2}}.
\]

\paragraph{A bounded product.}
Set $f(x)=\sqrt{\ln x}/x^{3/2}$ and $g(x)=\sqrt{(\ln x)/x}$. On $x\ge D$ the logarithmic derivative of $f$ is $(1/\ln x-3)/(2x)<0$. Also $-2g'(x)=(1-1/\ln x)f(x)\ge(5/6)f(x)$ since $\ln D>6$. As $g(x)\to0$, integration gives $\int_D^\infty f(x)\,dx\le(12/5)g(D)$. Hence
\begin{align*}
 \sum_{d>D}-\ln(1-z_d)
 &\le 6k^2\int_D^\infty\frac{\sqrt{\ln x}}{x^{3/2}}\,dx\\
 &\le \frac{72}{5}k^2\sqrt{\frac{\ln D}{D}}
 \le \frac{72\sqrt7}{160}<1.2 .
\end{align*}
If $d\le D$, \eqref{eq:rough} already gives $F(d)\le2\sqrt D$. For $d>D$, iterate \eqref{eq:norm} from $D+1$ through $d$. Exponentiating the last sum gives
\[
 F(d)\le F(D)\prod_{j=D+1}^{d}(1-z_j)^{-1}
 \le 2\sqrt D\,e^{1.2}
 \le 2\sqrt{1025}\,e^{1.2} k^2\sqrt{1+\ln k}.
\]
The last coefficient is less than $256$ since $\sqrt{1025}<33$ and $e^{1.2}<7/2$. For the latter inequality one may use $e<11/4$ and $e^{1/5}\le5/4$.

This completes the upper bound. The cutoff controls the dependence on $k$ without induction over smaller star numbers.

\section{Sharpness at prescribed VC dimension}\label{sec:examples}

On disjoint coordinate blocks, a product class permits all independent choices of one row from each factor. The VC dimensions add, since a set is shattered exactly when its part in each block is shattered there. The star numbers also add. A projection of a product is a product of projections, and the degree of a vertex is the sum of its factor degrees. This lets us tune the two parameters separately. A path and a cycle both have star number two, yet only the cycle realizes all four patterns on a pair of coordinates. A tree with many leaves does the opposite. It raises the star number while keeping VC dimension one.

\paragraph{Paths and trees.}
A leaf means a vertex of undirected degree one, including the root when applicable. In a rooted tree with $m$ edges, label each vertex by the incidence vector of its path from the root. Regard the edges as coordinates. The $m+1$ vertices give distinct rows. On two edges, one can never see all four patterns. Either one edge precedes the other on a root path or no path contains both. Thus the VC dimension is one if $m\ge1$.

Projection contracts the omitted edges and gives the same construction on the contracted tree. Indeed, Hamming distance counts edges of the unique path between two vertices, and after projection only retained edges count. The one-inclusion graph of the projection is exactly the contracted tree. If the original tree has $\ell\ge2$ leaves and $m\ge2$, its star number is $\ell$. Each edge incident to a contracted vertex leads into a distinct component containing an original leaf. Conversely, retaining just the pendant edges yields a star with $\ell$ leaves. A path gives the threshold example.

\paragraph{Cycles.}
On $m\ge2$ coordinates start at zero and flip coordinates $1,\ldots,m$ in order, twice. The $2m$ positions before returning to zero are distinct. Along a shorter arc between two vertices, each coordinate changes at most once, so Hamming distance equals arc length. Projection to $j\ge2$ coordinates gives the same cycle on those $j$ coordinates after repetitions are removed. A projection to one coordinate has degree one. Consequently the star number is two, as is the VC dimension since each pair of coordinates is shattered. A single free bit has both parameters one.

\paragraph{Completing Theorem~\ref{thm:main}.}
Use $k$ cycles with block lengths as equal as possible and add one free bit when $t$ is odd. This gives $\VC(C)=\sigma(C)=t$ and $2^{t\bmod 2}\prod_{i=1}^k(2m_i)$ rows, of order $d^k$ for fixed $t\ge2$. Dividing by $\binom{d}{k}$ gives $c_{2k+b}\ge 2^{k+b} k!/k^k$ for $b\in\{0,1\}$. The order of $c_t$ as $t$ grows remains open. At $t=1$, any three different rows project to a two-star. One coordinate separates one row from two, and another separates that pair. Three distinct corners in two bits contain a two-star. Hence $M_1(d)=2$ for $d\ge1$.

\paragraph{The exact three-star maximum.}\label{par:three}
For $d\ge3$, the cycle on $d-1$ coordinates times one bit gives $4(d-1)$ rows. For the converse use induction from the full three-cube. Let $n=|C|$ with $\sigma(C)\le3$, and $d\ge4$.

If $C$ contains an actual square in directions $a,b$, split it by the four patterns on those coordinates. In each part let $x$ be the corresponding corner. The sets of differences from $x$ form a chain. Otherwise two incomparable sets supply a private direction each, and on those two directions together with $a,b$ the two rows and the two adjacent corners give four neighbors of $x$. Each chain has at most $d-1$ members on $d-2$ remaining coordinates.

If there is no square, degree-three vertices cannot be adjacent. Along such an edge their two pairs of other directions are disjoint, since any common direction would give a square. Projecting away the edge direction would then give a four-star. Thus the $h$ vertices of degree three send $3h\le2(n-h)$ edges to other vertices. Hence $2e(C)\le2n+h\le12n/5$. Put $m=\min_i e_i(C)$. Deleting a least frequent direction and using induction gives
\[
 dm\le6n/5,\qquad n\le4(d-2)+m,\qquad
 m\le\frac{24(d-2)}{5d-6}<5.
\]
Integrality gives $m\le4$, completing the induction.

\begin{theorem}[Two prescribed dimensions]\label{thm:joint}
Fix $1\le v\le t$ and put $p=\min\{v,\floor{t/2}\}$. The maximum size of a class on $d$ coordinates with $\VC(C)=v$ and $\sigma(C)=t$ is $\Theta_{v,t}(d^p)$ as $d\to\infty$. The same order holds with both equalities relaxed to upper bounds.
\end{theorem}
\begin{proof}
Intersect Theorem~\ref{thm:main} with the Sauer--Shelah upper bound $\sum_{i=0}^v\binom{d}{i}$. The case $t=1$ was just proved. Write $t=2k+b$, $b\in\{0,1\}$, with $k\ge1$.

If $v\le k$, use $v-1$ paths and one tree with $t-2(v-1)$ leaves. Such a tree can be made arbitrarily long by subdividing a single edge. Assign each of the $v$ factors order $d/v$ coordinates. The star numbers sum to $t$ and the VC dimensions to $v$, with one linear factor in the number of rows per block.

If $v>k$, use $k$ blocks and $b$ free bits. Make $v-k-b$ of the blocks cycles and the others paths. The number of cycles lies between zero and $k$. Each block contributes two to the star number, and changing a path to a cycle adds one to the VC dimension without changing its growth exponent. Equalizing the block lengths up to rounding gives order $d^k$ rows.
\end{proof}

For example, at $t=5$ a five-leaf tree gives linear growth at $v=1$. Two paths with one extra leaf on one path give quadratic growth at $v=2$. Adding a free bit to two ordinary paths, then replacing zero, one, or two of those paths by cycles, gives quadratic growth at $v=3,4,5$, respectively.

\section{When the task tree can be smaller}\label{app:reuse}
\subsection{When different answers can reuse positions}\label{sec:conditional}
Fix the history of task $v$. Let $F(v,z)$ be its children after a feasible answer $z$. Define
\[
 L_v=\max\left\{1,\max_z\sum_{u\in F(v,z)}L_u\right\},\qquad
 S_v=\max\left\{1,2\max_z\sum_{u\in F(v,z)}S_u\right\}.
\]
At a leaf $S_v=L_v=1$. At height $h_v>1$, sum $S_u\le2^{h_v-2}L_u$ over each answer and then maximize. Thus at the root $S\le2^{h-1}L$. The maximum is over feasible answers. Different children of a single answer may still attain their maxima on different targets.

\begin{proposition}[Sharing positions]\label{prop:share}
Such a program satisfies $R(C)\le12t(h+\log L)$.
\end{proposition}
\begin{proof}
Start at the empty address. For each nonempty child set let $B=\sum_u S_u$. Assign child $u$ a suffix of length $\ell_u=\max(1,\ceil{\log(B/S_u)})$. Since $2^{-\ell_u}\le S_u/B$, Kraft's inequality permits prefix-free suffixes. Fix one such assignment by increasing length and then child index. Different answers can reuse addresses. Even for a single child, $2^{\ell_u}S_u\le2B\le S_v$. Multiplication along a path yields $2^{\sum\ell_u}S_{\mathrm{last}}\le S$. Hence the concatenated addresses fit in $H=\floor{\log S}$ bits.

Use $\alpha=2$ and complete the addresses to a binary tree. A position skipped along a suffix returns $\bot$, but its descendant task is still specified by earlier real ancestors. Unused branches are dummy throughout. Its $2^H$ leaves at depth $H+1$ give $G=2^{2H+1}\le2S^2$. Lemma~\ref{lem:reverse} yields
\[
 6t\log G\le 6t(1+2\log S)
 \le 6t(2h-1+2\log L)\le12t(h+\log L).
\]

\end{proof}

In decreasing order of $L_u$, the $j$th child satisfies $jL_u\le L_v$. Thus $\sum\log j\le\log L$ on each path. Conversely, a uniform path bound $D$ on this sum would allow prefix lengths $1+\ceil{2\log j}$, since $\sum_{j\ge1}1/(2j^2)<1$. A path with $k\le h-1$ edges therefore uses at most
\[
 \sum_{i=1}^k(1+\ceil{2\log j_i})
 \le2k+2\sum_{i=1}^k\log j_i\le 2(h-1)+2D .
\] Achieving $D=O(t)$ at height $O(t)$ would suffice for a general quadratic bound. The signed construction alone gives only $O(t\log(t+1))$ for $D$.

\paragraph{The cost of counting unused positions.}
Consider an $m$-cube times a threshold chain of at least three rows. Projected degrees add, so $t=m+2$. Projecting onto the cube shows that both centered budgets are at least $m$ for every orientation. Choosing left children for the first $m-1$ steps of the full template in Lemma~\ref{lem:template} already gives $(m+1)^{m-1}$ distinct paths. Thus even the best orientation gives $6t\log G=\Theta(t^2\log t)$ at $\alpha=2$. Reading the cube and then searching the chain conditionally costs at most $\log(1/p_x)+m+2$.

\subsection{Why a large child index is hard to charge locally}\label{sec:rank}
A useful way to estimate $L$ is to ignore the center requirement temporarily. In each task let $A,B$ be the largest orders of an identity submatrix and its bitwise complement, respectively, in the local table. Both orders lie in $[1,t+1]$ on nonconstant tasks, since omitting one column supplies a center. For a child $i$ let $A_i,B_i$ denote its orders.

\paragraph{A sufficient condition.}
Suppose for each child, in at least one of the two directions, a largest witness can be chosen so that each of its rows differs from the background bit in at most $k$ other child groups. The background is zero for the identity and one for its complement. Assume $k$ is fixed and the condition holds at every split. Then $R(C)=O_k(t^2)$ for the program of Lemma~\ref{lem:template}.

Indeed, group the children by their chosen direction. In the zero group select each child independently with probability $1/2$. Keep each matched row and column from a selected witness if its row is zero on every other selected group. Together the kept pairs form an identity submatrix. Each survives with probability at least $2^{-k-1}$. Thus the sum of $A_i$ in the zero group is at most $2^{k+1}A$. The symmetric statement holds for $B_i$ in the one group. As $A_i\le A$ and $B_i\le B$, this gives
\[
                  \sum_i A_iB_i\le2^{k+2}AB .
\]
By induction on the height, $L\le(t+1)^2\,2^{(k+2)(h-1)}$ when only nonconstant tasks are kept. Proposition~\ref{prop:share} proves the assertion.

\paragraph{A single split can defeat local accounting.}
Fix $m\ge3$, $b=2m$, and $m$ groups of $2b$ columns, plus a column $c$. Let $z=0^b1^b$. For each $i$ include the following rows. A flip ranges separately over all $b$ positions of the indicated half.
\begin{center}
\begin{tabular}{ccll}
\toprule
Row & $c$ & Group $i$ & Every other group\\
\midrule
$y_i$ & 1 & all zero & all one\\
$z_i$ & 0 & $z$ & all zero\\
$u_{i,a}$ & 0 & $z$ with left bit $a$ flipped & all one\\
$v_{i,a}$ & 0 & $z$ with right bit $a$ flipped & all zero\\
\bottomrule
\end{tabular}
\end{center}
The column $c$ alone is a maximal chain. Each other column misses $y_i$ for its own group and is one somewhere with $c=0$. On answer zero, each column of group $i$ has just one possible left witness $y_i$ and no right witness. Each resulting child contains a full $2b$-star centered at $z$, and has both orders at least $b$.

In the parent, ignore $c$ first. An identity witness using at most two columns per group has order at most $2m=b$. If it uses three or more from one group they must all be left columns. A mixed selection cannot isolate a left bit, and three right bits cannot be isolated. Only the corresponding $u$ rows can isolate the selected left bits, so no other group can contribute. For a complemented identity the same argument uses right bits and $v$ rows. Restoring $c$ gives $A,B\le b+1$. Any star splits by its center bits, so $\sigma\le A+B$.

Consequently some child has index $m$ while $A+B+\sigma$ drops by at most four. No constant multiple of one plus this local drop can pay $\log m$. This does not rule out amortization. In fact there is a short direct strategy. Read $c$ and two bits per half in each group. If $c=1$ the all-zero group identifies the row. Otherwise the unique group with a sampled zero on the left and a sampled one on the right is the active group. Read it in full. The cost is $O(t)$ for $t=\sigma(C)$.

\section{When threshold structure lowers the cost}\label{sec:packing}

Throughout this appendix let $t\ge1$ be an integer upper bound on the star number of the initial table. A triangular submatrix gives ordered tests on a selection of rows. Other rows can violate that order. We give a criterion that uses actual answer cells and then show what a failure of a general quadratic bound would force inside them.

An \emph{answer cell} fixes some labels and contains all rows consistent with them. Allow the entire table. A \emph{row chain} consists of rows comparable in the coordinatewise order, in a fixed orientation. Write $w(V)$ for the minimum number of such chains covering $V$. Unlike an ordered family of columns, a row chain need only cover a part of the table. For $r\ge1$ let $P_r(C)$ be the largest number of pairwise disjoint nonempty answer cells $V$ with $w(V)>r$. Set
\[
       \rho_t=\max_{1\le i\le t}\frac{i}{\log\max(2,i)} .
\]
For $t\ge4$ we have $\rho_t=t/\log t$.

\begin{theorem}[Locating a region covered by chains]\label{thm:packing}
If $\sigma(C)\le t$, then
\[
 R(C)\le (r-1)(t+2)+2+t+\rho_t\log\max\{1,P_r(C)\}.
\]
Thus $r=O(t)$ and $P_r(C)\le(t+1)^{O(t)}$ suffice for quadratic redundancy.
Constant $r$ and polynomial $P_r(C)$ suffice for linear redundancy.
\end{theorem}

\paragraph{A reusable observation.}
On the current candidates, give each varying column a default bit. Let $D_j$ consist of rows violating the default on column $j$. Keep a minimal subfamily with union $\bigcup_j D_j$, possibly empty. Each retained set has a private row deviating on that column alone among the retained tests. If a default row exists, these private rows form a star around it. Otherwise omit one test to obtain a center from its private row. Thus at most $t+1$ tests remain and at most $t$ must be asked to find a first deviation or certify all defaults. When there are $t+1$ tests, the last deviation is inferred if all previous tests match. The all-default row, when present, is unique on a table of distinct rows.

\begin{lemma}[Eliminating a chain]\label{lem:chain}
If $w(V)\le r$ then $R(V)\le(r-1)(t+2)+2$.
\end{lemma}
\begin{proof}
Fix at most $r$ covering row chains once and for all. If they overlap, assign each row to its first chain and discard empty parts. Keep this partition and its coordinate orientation throughout, intersecting each part with the surviving rows. Stop at a singleton. With one part left, use ordered search since a coordinate separating consecutive rows tests that cut. Otherwise start a round by searching a maximal column chain as in Lemma~\ref{lem:template}. In the resulting gap $U$, assign default zero to columns on the left and one to those on the right. Apply the observation above on $U$.

If a deviation occurs on a left column $P$, all surviving rows have bits $01$ on $(A,P)$, whereas its outside witness $y$ has $10$. A right deviation gives $10$ on $(B,P)$ against $01$. In either case every surviving row is incomparable with $y$. The fixed part containing $y$ was nonempty at the start of the round. It now vanishes permanently, even if $y$ itself was eliminated when learning the gap. This holds also when the final deviation is inferred after $t$ probes. With no deviation the row is known, including when the cover was empty.

Each continuing round loses at least one part. A terminal deviation-free round can start only with at least two parts left. Thus in either case there are at most $r-1$ rounds and at most one further ordered search. Each round costs at most $t$ ordinary probes. The conditional information terms of the ordered searches sum to at most $\log(1/p_x)$, since the omitted information terms of the ordinary probes are nonnegative. Applying Lemma~\ref{lem:order} proves the bound.
\end{proof}

\begin{lemma}[Paying for disjoint cells]\label{lem:packing}
Let a hereditary family of easy row sets contain all singletons and satisfy $R(V)\le F$ on each easy set. Let $P(V)$ count the maximum number of pairwise disjoint nonempty non-easy answer cells within $V$. Then
\[
             R(C)\le F+t+\rho_t\log\max\{1,P(C)\}.
\]
\end{lemma}
\begin{proof}
For disjoint cells $V_i\subseteq V$, we have $\sum_i P(V_i)\le P(V)$ by uniting their packings. Also $P(V)=0$ for a nonempty cell exactly when it is easy. Set $P(\varnothing)=0$.

If the current cell is easy, immediately switch to its terminal strategy, using its conditional prior. Otherwise start a round at $V$. In every varying column choose the side with smaller $P$ as its deviation side, breaking ties arbitrarily. Keep this orientation throughout the round. Take a minimal cover as above. At each step ask the remaining test whose deviation side, intersected with the surviving rows, has largest $P$. After each answer, switch immediately if the surviving cell is easy, even along the default path. Otherwise end the round at the first deviation. When the initial cover contains $t+1$ tests and the first $t$ match, count the inferred deviation as position $t+1$ with no additional query. If all retained defaults hold, only one row remains and the cell is easy.

If a first deviation at position $i$ leaves a non-easy cell $V'$, the first $i$ deviation cells, each taken just before its own test, are disjoint. Their packing numbers are nonincreasing by greedy choice and restriction. Each was initially bounded by $P(V)/2$. Hence
\[
                  P(V')\le P(V)/\max(2,i).
\]
For $i\le t$ the definition of $\rho_t$ bounds the cost by $\rho_t\log(P(V)/P(V'))$. For $i=t+1$ the actual cost is at most $t\le\rho_t\log\max(2,t)\le\rho_t\log(P(V)/P(V'))$. Each continuing round at least halves a positive integer. Summing only over these rounds costs at most $\rho_t\log P(C)$ when $P(C)>0$. We never take the logarithm of zero. The one round first entering an easy cell costs at most $t$, and if $P(C)=0$ no round is run. In the terminal cell $U$ the bound is $\log(p(U)/p_x)+F\le\log(1/p_x)+F$.
\end{proof}

Combining the two lemmas proves Theorem~\ref{thm:packing}. Computing an optimal packing is only an existence argument here.

\paragraph{Two tests of the criterion.}
Start with the $d$ unit rows and their complements on $d\ge4$ columns. Append $n$ zero columns. Add all prefixes and suffixes of ones on the new columns, with zeros in the old columns. The latter rows form two chains. Every cell requiring more chains must touch one of the original $2d$ rows, so $P_2\le2d$. Since $t=\sigma(C)\ge d$, the redundancy is $O(t)$ independently of $n$. Yet the new columns realize arbitrarily large triangular submatrices and every pair realizes all four patterns.

Conversely, take the product of three prefix chains of length $n+1$ on disjoint blocks. Its star number is six for $n\ge2$, and three ordered searches have redundancy at most six. Fixing each possible first factor leaves a grid with an antichain of size $n+1$, so $P_r\ge n+1$ for $r<n+1$ in the displayed orientation. A uniform bound on this packing number is therefore too much to require.

\subsection{What a counterexample to a quadratic bound would contain}

Write $\tau(S)$ for the largest order of a submatrix with entries $\mathbf{1}[i\le j]$ after selecting and ordering rows and columns. We use the bound
$|S|\le(1+\sigma(S)+\tau(S))^{c\,\VC(S)}$ of \citet[Theorem 1]{hs26} with a universal constant $c$ for every finite binary class.
Its use here is confined to interpreting the next packing bound.

\begin{proposition}\label{prop:obstacle}
If $Q=R(C)>2t$, there exist at least $2^{(Q/2-t)/\rho_t}$ disjoint answer cells, each with redundancy greater than $Q/2$. Along any sequence with $Q/t^2\to\infty$, at each fixed depth of the recursion obtained by applying the first assertion to every parent, \emph{every} choice of one representative from each child of a given parent has threshold dimension $t^{\omega(1)}$.
\end{proposition}
\begin{proof}
Redundancy is hereditary under removing rows. Extend a prior on the subset by assigning mass $\epsilon$ to the omitted rows, prune the resulting tree, and let $\epsilon$ tend to zero. Apply Lemma~\ref{lem:packing} with easy sets defined by $R(V)\le Q/2$ and rearrange. At each fixed level $j$ the parent has redundancy at least $Q/2^j$, and the same star upper bound $t$ applies. The number of children is $(t+1)^{\omega(t)}$. The representatives are distinct with VC dimension at most $t$, so the quoted size bound gives the claim.
\end{proof}

One can even choose representatives whose \emph{individual} answers preserve difficulty. In a cell $H$ with $R(H)>t$, mark all nonempty one-answer sides of redundancy strictly below $R(H)-t$. Both sides of a column cannot be marked, since asking it would give a better tree. A minimal cover of the union of marked sides needs at most $t$ actual queries by the private-row argument. Its complement $U$ must be nonempty with $R(U)\ge R(H)-t$ or the resulting strategy would contradict $R(H)$. Every $x\in U$ therefore satisfies
\[
        R(\{y\in H:y_i=x_i\})\ge R(H)-t\qquad\text{for each }i .
\]
This conclusion applies separately to each answer. A sequence of answers can still isolate one row. In particular, the representative threshold matrices in Proposition~\ref{prop:obstacle} need not order all the underlying cells.

\section{Constructing the identification tree}\label{app:algorithm}

Let $n=|C|\ge2$ and $d\ge1$. Give the rows positive rational weights, with $\beta$ bits in total for their numerators and denominators. Scaling all weights by the same positive number affects neither the deletion order nor the code probabilities. A singleton needs no questions. Write $s=\min_f s_f$.

\paragraph{Store only occupied addresses.}
Run the deterministic rule of Lemma~\ref{lem:template} separately on each target, using the local row set specified by its ancestor outputs. An active chain uses at least one column, and each unused varying column passes to just one child for that target. Thus at most $d$ slots are active on one row, counting all branches. Their union is ancestor-closed and has $m\le nd$ addresses. No capacity test is required to generate an address. Append its side and witness index, with index at most $n$. Determinism makes the simulations agree whenever the ancestor histories agree. The budgets prove these addresses fit for the actual star parameters, even if the algorithm never computes them. A slot absent from a particular row's list has output $\bot$. Pruning a globally unused subtree preserves all distinctions and cannot increase $G$, by the leaf deletion inequality.

\paragraph{Find an orientation good for this construction.}
At every occupied slot start with a zero-centered one-star on a varying column. Also record the zero-centered $(m'-1)$-star given by a right cover of size $m'\ge2$ by dropping one private column. Lift each recorded star up the path to the root. A right step preserves it by inclusion. At a left step add the anchor and outside witness as in Lemma~\ref{lem:template}. Let $r$ be the maximum order obtained. Then $r\le s_f\le t$. Every active path has at most $r-1$ left turns. Every right cover has at most $r+1$ groups. Right turns and left covers satisfy the symmetric bounds $t-1,t+1$. Consequently occupied addresses embed in the template with budgets $(r,t)$: at a slot after $i$ left and $j$ right turns, lifting gives at most $r-i+1$ right groups and $t-j+1$ left groups.

For a maximizing support $J$, replace $f$ by its flip on $J$. For any minimizer $f^*$ the restriction to $\{j\in J:f_j=f_j^*\}$ is a star centered at $f^*$ there, so at most $s$ positions agree. Hamming distance to $f^*$ changes by at most $2s-r$. It cannot decrease strictly for $d+1$ consecutive flips. Keep a trial of minimum $r$ among $d+1$ builds. This certifies $r\le\min(2s,t)$ for the occupied addresses. This controls the tree cost. It does not certify $s_f\le2s$. Indeed on zero and the $d$ unit rows, majority gives $s_f=d$ and any row gives at least $d-1$, whereas all ones give $s=1$ for $d\ge2$.

\paragraph{Choose the schedule exactly.}
Clear denominators with their product. Every initial integer weight is less than $2^{\beta}$. A necessary slot is active on its target because all witnesses see the same task and a dummy is constant. Thus $r_x\le d$, and each updated weight is less than $2^{\beta+2d}$. A sum over any set of rows uses at most $\beta+2d+\ceil{\log n}+1$ bits. Depths in the pruned tree are at most $d$, so $G\le m\alpha^d$. For each candidate leaf group the rows by their outputs on all other retained slots. Exactly the groups with more than one output on the candidate contribute to its increment, which is three times their total current mass. Compare ratios by integer cross multiplication and break ties by address. This uses $O(\beta+d\log(d+1)+\log(nd+1))$ bits for integer bases $2,\ldots,d+1$. Run all these bases and keep the smallest final weight sum. Its logarithmic ratio to the initial sum bounds redundancy, so this attains the claimed minimum without computing $t$ or $G^\gamma$.

In particular this algorithm also guarantees $36t^2\log(s+1)$. For $s\ge2$ use base two and $4(2s+1)\le(s+1)^3$. For $s=1$ use \eqref{eq:signed} with the certified budget at most two in place of $s$. The right side is at most $2t+1+\log(t+1)+(t-1)\log 3\le5t$.

\paragraph{Emit questions.}
Process slots in forward order within each current leaf. Skip fixed outputs. Sort other patterns in chain order and apply Lemma~\ref{lem:order}. For a total mass $W$ and a pattern of mass $w$ preceded by mass $a$, its code has length $l=1+\ceil{\log(W/w)}$. Its integer value, padded on the left with zeros, is
\[
 \left\lfloor\frac{2^l(2a+w)}{2W}\right\rfloor .
\]
Compute $l-1$ by finding the least $k$ with $2^k w\ge W$. Both the length and the bit lengths of the shifted integers are $O(\beta+d+\log(n+1))$. Each fork of the compressed code trie separates a prefix from a suffix of the surviving patterns. A chain column separating the two adjacent boundary patterns realizes the fork. Replace the current leaf by this binary subtree. Lemma~\ref{lem:reverse} ensures that the final leaves are the $n$ individual rows. Each internal node has two children, hence there are exactly $2n-1$ nodes.

\paragraph{Running time.}
Each local chain and cover takes $O(n^2d^2)$ table operations by direct scans. For each base, at most $m^2$ candidates require comparing at most $n^2$ pairs of $m$ outputs of length at most $d+1$. The forward pass sorts at most $n$ patterns per slot and scans at most $d$ columns per fork. With the bit bounds above, all $d+1$ builds and $d$ schedules take polynomial time.

\section{A lower bound with independent answer noise}\label{app:noise}
The two open problems concern truthful answers. Here we allow independent flips with known probability $0<\eta<1/2$, including on repeated queries. A randomized learner must recover each target with error at most $0<\delta<1/2$. We count the conditional expected number of queries $\mathbb E_x Q$ on input $x$, over the noise and the learner's randomness.

The order of the worst-case cube bound already follows by computing parity from the recovered row \citep{feige94noise,gu26noise}. In particular, parity has total influence $t$ in the bound of \citet{gu26noise}. We give a direct argument for identification that also controls the average over targets and displays the dependence on $\delta$.

\begin{proposition}[Neighboring targets]\label{prop:noise}
Let $\bar d>0$ be the average degree of the one-inclusion graph on the actual rows of $C$. Write $h_2$ for binary entropy and $D_\eta=(1-2\eta)\log((1-\eta)/\eta)$. Then
\[
 \frac{1}{|C|}\sum_{x\in C}\mathbb E_x Q
 \ \ge\ \frac{\bar d}{D_\eta}
 \left[(1-\delta)\log\frac{\bar d}{\delta}-h_2(\delta)\right].
\]
\end{proposition}
\begin{proof}
Assume all expectations are finite. For adjacent rows $x,y$ differing at coordinate $i$, let $N_i$ count probes of $i$ and put $e_{yx}=\Pr_y(\widehat x=x)$. Each probe of $i$ contributes $D_\eta$ in expected log likelihood ratio under $x$ against $y$. Other coordinates contribute zero. The query and stopping rules agree given the same past and random seed. Thus, with $\mathrm{kl}$ denoting binary relative entropy in bits, data processing for the event of reporting $x$ gives
\[
 D_\eta\mathbb E_x N_i
 \ \ge\ \mathrm{kl}(\Pr_x(\widehat x=x),e_{yx})
 \ \ge\ (1-\delta)\log(1/e_{yx})-h_2(\delta).
\]
For a random stopping time, first truncate at $n$ probes and use the event of reporting $x$ by then. Let $n$ increase and use monotone convergence for the counts and lower semicontinuity for relative entropy.

Sum over both orientations of each edge. At fixed $x$ the outgoing edges use distinct coordinates, so the left side sums to at most $D_\eta\sum_x\mathbb E_x Q$. At fixed $y$ the wrong reports are disjoint, so $\sum_{x\sim y}e_{yx}\le\delta$. The average of $e_{yx}$ over the $|C|\bar d$ oriented edges is at most $\delta/\bar d$. Jensen's inequality for $-\log$ proves the claim.
\end{proof}

\paragraph{Consequence for the information term.}
On $C=\{0,1\}^t$ the average degree and star number both equal $t$. For the uniform prior, $\log(1/p_x)=t$ for all targets. Fix $\eta$ and $\delta$. Even after dividing self-information by the binary symmetric channel capacity $1-h_2(\eta)$, the preceding bound gives
\[
 \max_x\left(\mathbb E_x Q-\frac{\log(1/p_x)}{1-h_2(\eta)}\right)
 \ge \frac{1-\delta}{D_\eta}\,t\log t-O_{\eta,\delta}(t).
\]
A projected star alone need not give this average degree. The cube suffices to rule out a uniform linear remainder under this noise model.

\section{Exact panel costs and a sharp composition bound}\label{app:panels}
Throughout this appendix $m\ge2$, $k\ge1$ and $m(k+1)-1\le t$. We use $C_{t,m,k}$, $N$, $N_-$ and $D$ from Section~\ref{sec:lower}. The tree need not respect panel boundaries.

\subsection{Worst height and worst prior}
\begin{proposition}
The optimal worst height is $D$. Under the uniform prior the optimal redundancy is exactly $D-\log N$. If $k=1$ or $2^{m-1}\ge kt$, then
\[
 R(C_{t,m,k})=D-\log N_-.
\]
\end{proposition}
\begin{proof}
For the height bound, make $k$ passes, checking one fresh light per panel in each pass. At the first lit light read the rest of that panel. This costs at most $t+(m-1)k$. If all passes were dark, the active panel has used all its faults. One fresh light in each of up to $m-1$ panels locates it for a total of at most $mk+m-1\le t$ questions. Section~\ref{sec:lower} gives the reverse bound. For example, $t=119,m=40,k=2$ gives $D=197$, $N=285640$ and $N^2<2^{37}$, so even the uniform-prior redundancy exceeds $3t/2$.

For the worst prior, the issue is to keep high-probability targets from paying the full height. Order the panels by decreasing mass, retaining this order in each pass. In panel $i$ let $p_F$ be the original, unconditioned mass of the row with fault set $F$. For a set $S$ of $j$ already tested dark lights in this panel put
\[
 A_j(S)=\sum_{F\supseteq S}\frac{p_F}{\binom{|F|}{j}}.
\]
Initially $A_0\le1/i$. Until $j=k-1$, choose a fresh light minimizing $A_{j+1}(S\cup\{v\})$. Each $F$ with $|F|>j$ contributes $(j+1)p_F/\binom{|F|}{j}$ to the sum over $v\notin S$. Thus
\[
 \sum_{v\notin S} A_{j+1}(S\cup\{v\})\le(j+1)A_j(S),
 \qquad A_j(S)\le\frac1{i\binom tj}.
\]
For the $k$th pass choose any fresh light.

Suppose the first lit answer occurs in panel $i$ after $j$ earlier passes. Reading the entire panel would leave
\[
 D-q_{\mathrm{full}}=(k-1-j)(m-1)+m-i
\]
queries of slack. The desired inequality is $N_-p_F\le2^{D-q}$.
If $j<k-1$, put $u=k-1-j$. The mass bound gives
\[
 N_-p_F\le\frac mi
 \frac{\binom{t}{k-1}\binom kj}{\binom tj}
 =\frac mi\frac{k}{u+1}\binom{t-j}{u}
 \le 2^{m-i}(kt)^u.
\]
The stated condition suffices. If $j=k-1$, the possible rows are $F=S$ and $F=S\cup\{v\}$ for a remaining light $v$. Check these $t-k$ lights in decreasing order of $p_{S\cup\{v\}}$, stopping at a fault. For $F=S$, $p_F\le A_j$. A fault at rank $r$ has $p_F\le kA_j/r$ and saves $t-k-r$ more queries. Since $r2^{t-k-r}\ge t-k\ge k$, the inequality holds in both cases, using $m/i\le2^{m-i}$. Finally the all-dark branch costs at most $t$. For $k=1$ we have $N_-=m\le2^{m-1}$. For $k\ge2$ the condition $2^{m-1}\ge kt$ gives $N_-\le mt^{k-1}\le 2^{k(m-1)}$. This proves the upper bound for every positive prior. The lower bound follows by concentration as in Section~\ref{sec:lower}.
\end{proof}

\subsection{A coefficient of two under repeated composition}
\paragraph{Products preserve any finite gap.}
In fact $R(C\times E)=R(C)+R(E)$. The upper bound uses successive conditional searches. For positive weights put $D_w(C)=\min_T\max_x w_x2^{q_T(x)}$. A singleton costs its weight. Otherwise $D_w$ is twice the minimum, over splitting tests, of the larger restricted cost. Induction on the number of rows gives $D_{w\otimes v}(C\times E)=D_w(C)D_v(E)$ since a first test in one factor leaves the other unchanged. Taking logarithms and suprema over product priors proves the reverse inequality. Star numbers add by projection, so any finite ratio persists under all powers.

\paragraph{A closed family.}
For a fixed orientation of the columns, let $a(C)$ and $b(C)$ be the largest orders of projected stars centered at all zeros and all ones, respectively. Write $A(C)$ for the largest number of columns whose projection contains every unit vector, without requiring the zero row. Allow order zero throughout.

\begin{proposition}
The inequality $R(C)\le a(C)+b(C)$ is preserved by whole-table complementation, full Cartesian products and disjoint activation. The last operation takes tables on disjoint coordinate sets, none containing a zero row. Each new row uses one child row and pads all other blocks with zeros.

In particular, starting from threshold chains and tables containing the all-ones row and every single deletion of that row, these operations give $R(C)\le2\sigma(C)$ with asymptotically sharp coefficient two.
\end{proposition}
\begin{proof}
Ordered search costs a threshold chain at most two extra questions, and a nonconstant chain has $a,b\ge1$. For a table containing the stated rows, $b$ equals the width, so reading all columns suffices. Complementation exchanges $a,b$. In a full product each of $a,b$ adds: project the center and arms to each factor for one direction and concatenate centers and change one factor at a time for the other. Identify the factors successively with their conditional priors. Information costs telescope even when the prior correlates the factors.

For the last operation let $a_i,b_i,A_i$ denote the child parameters. For every $i$,
\[
 a(C)\ge a_i+\sum_{j\ne i}A_j,\qquad b(C)\ge b_i.
\]
Indeed a zero center from child $i$ remains zero on every other block. Append the unit-vector witnesses there. If $a_i=0$, any row in that child supplies the center on the empty projection.

Reserve a block $h$ of largest $A_h$ for last. For each other block choose an inclusion-minimal set of columns hitting every row of the child at a one. Each retained column has a private row, so there are at most $A_j$ columns in block $j$. Test these sets until a one identifies the active block or infer block $h$ if all tests fail. For any actual block $i$ this costs at most $\sum_{j\ne h}A_j\le a(C)-a_i$. Now run its tree using the prior conditioned on block $i$, reusing any answers already known. The conditional information cost is at most $\log(1/p_x)$. The total overhead is at most $a(C)-a_i+a_i+b_i\le a(C)+b(C)$.

A single active panel with at most $k$ faults is a permissible starting table. The last operation builds $C_{t,m,k}$ in one step. The lower bound of Section~\ref{sec:lower} proves sharpness in this family. This proof does not cover arbitrary unions with overlapping supports.
\end{proof}

\end{document}